\documentclass[10pt,twocolumn,letterpaper]{article}

\usepackage[pagenumbers]{cvpr}

\usepackage{multirow}

\usepackage{tabularx,array}
\newcolumntype{Y}{>{\raggedright\arraybackslash}X}
\usepackage{cuted}

\makeatletter
\patchcmd{\@maketitle}{\vskip .375in}{\vskip 0pt}{}{\PackageError{preprint}{Title spacing patch failed}{}}
\patchcmd{\@maketitle}{\vspace*{24pt}}{\vspace*{12pt}}{}{\PackageError{preprint}{Title spacing patch failed}{}}
\makeatother
\usepackage{placeins}

\definecolor{cvprblue}{rgb}{0.21,0.49,0.74}
\usepackage[breaklinks,colorlinks,allcolors=cvprblue]{hyperref}
\hypersetup{
  pdftitle={Freedom to Group: Gaussian Object Representations for Volumetric Instance Segmentation},
  pdfauthor={Paul B\"uschl, Julia Wolleb, Ezequiel de la Rosa, Julian McGinnis, Murong Xu, C\'esar Nombela-Arrieta, Bjoern Menze}
}

\title{Freedom to Group: Gaussian Object Representations for Volumetric Instance Segmentation}

\author{%
Paul B\"uschl$^{1,2,6}$\quad Julia Wolleb$^{1,3}$\quad
Ezequiel de la Rosa$^{1,6}$\quad Julian McGinnis$^{4,5}$\\
Murong Xu$^{1,6}$\quad C\'esar Nombela-Arrieta$^{2}$\quad Bjoern Menze$^{1,6}$\\[3pt]
\begin{minipage}{.97\textwidth}
\centering\small
$^{1}$Department of Quantitative Biomedicine, University of Zurich, Zurich, Switzerland\\
$^{2}$Department of Medical Oncology and Hematology, University Hospital Zurich, Zurich, Switzerland\\
$^{3}$Department of Computer Science, ETH Zurich, Zurich, Switzerland\\
$^{4}$Department of Computer Science, Technical University of Munich, Munich, Germany\\
$^{5}$Munich Center for Machine Learning (MCML), Munich, Germany\\
$^{6}$ETH AI Center, ETH Zurich, Zurich, Switzerland\\[2pt]
{\tt paul.bueschl@uzh.ch}
\end{minipage}%
}

\begin{document}
\maketitle
\begin{strip}
\centering
\includegraphics[width=0.89\textwidth]{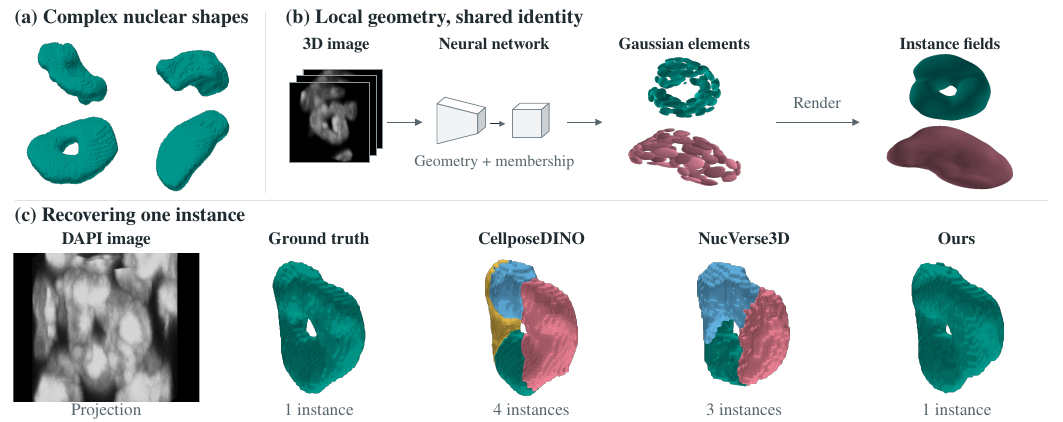}
\captionsetup{hypcap=false}
\captionof{figure}{\textbf{For nuclear instance segmentation in 3D microscopy, a complex shape can still be a single object.} (a) Annotated 3D nuclei illustrate diverse shapes. (b) A network predicts local Gaussian geometry and soft object membership. The input and network are schematic; real predicted Gaussian elements and thresholded continuous instance fields are shown for two nuclei. Colors identify the illustrated objects. (c) On an illustrative bone-marrow test nucleus shown on the DAPI image, fine-tuned CellposeDINO and NucVerse3D predict four and three instances, respectively, while ours predicts one instance close to the ground truth segmentation.}
\label{fig:teaser}
\captionsetup{hypcap=true}
\end{strip}

\begin{abstract}
Recovering irregular nuclei as complete, separate objects is essential for quantitative 3D microscopy, where fragmentation distorts object counts and measured shapes. We introduce Freedom to Group, a novel volumetric instance representation framework in which learned local Gaussian elements and their object memberships directly define continuous instance fields. Given a 3D intensity volume, a network jointly refines Gaussian geometry and membership in object slots under volumetric instance-mask supervision. Elements with different positions, extents, and orientations can thus represent one irregular object. Across four nuclear test cohorts, Freedom to Group leads the evaluated methods in mean instance F1 (86.34\%) and panoptic quality (68.25\%), exceeding the strongest baseline by 2.29 and 2.34 percentage points, respectively. On held-out bone-marrow scans, it improves instance F1 from 74.67\% to 78.81\% while reducing the fraction of nuclei involved in split errors from 11.71\% to 1.79\% relative to fine-tuned CellposeDINO. Experiments with separately trained models on CT, electron microscopy, and MRI demonstrate applicability beyond nuclear microscopy. The predicted Gaussian parameters and memberships can be stored to render instance fields on different voxel grids without re-encoding the image. Freedom to Group offers a new perspective on volumetric instance segmentation: learning complex objects as groups of adaptable local shape elements with a shared identity and continuous, grid-independent instance fields.
\end{abstract}

\section{Introduction}
\label{sec:intro}
Measurements of cell numbers, spatial organization, and nuclear morphology in 3D microscopy depend on recovering individual nuclei as complete, separate objects~\cite{gomariz2018spatial,biedzinski2020microtubules}. Instance segmentation assigns a distinct label to each nucleus, separating it from its neighbours and the background. In bone marrow, nuclei can be kidney-shaped, ring-like, or lobulated~\cite{ahn2017intravital}. A prediction can closely match the foreground of such a nucleus yet divide it into several instances (Fig.~\ref{fig:teaser}). Such fragmentation changes object counts and measured shapes even when little foreground is missed.

Existing methods recover instances by following predicted flow fields, clustering voxel embeddings, or predicting masks from object queries~\cite{stringer2021cellpose,lalit2021embedseg,cheng2022mask2former}. Flexible voxel masks capture irregular shapes but do not guarantee consistent instance identity across a nucleus. The challenge is to preserve local shape detail while assigning all parts of an object to the same group and keeping neighbouring objects separate.
We address this by jointly learning local shape elements and their object memberships, separating geometric representation from instance identity.

We introduce \emph{Freedom to Group}, which predicts local Gaussian elements and their object memberships from a 3D intensity volume (Fig.~\ref{fig:teaser}(b)). Each Gaussian describes local shape through its learned position, extent, and orientation. Object slots are feature vectors representing candidate instances~\cite{locatello2020slot}; they aggregate element features and return object-level context for joint geometry and membership refinement. Membership-weighted Gaussian contributions define continuous instance fields, trained through supervision on their rendered masks. Stored geometry and memberships form object tokens for mask rendering on different voxel grids without re-encoding the image. An optional variant adds intensity parameters to the same geometry for image-intensity rendering from the stored representation.

With equal weighting of four nuclear test cohorts, \emph{Freedom to Group} achieves the highest mean instance F1 and panoptic quality (PQ) among the evaluated methods at an intersection-over-union (IoU) threshold of 0.5. On held-out bone-marrow scans, split errors involve 1.79\% of eligible nuclei, compared with 11.71\% for fine-tuned CellposeDINO~\cite{cellposeModels2026}. Experiments with separately trained models on CT, electron microscopy, and MRI demonstrate applicability beyond nuclear microscopy.

To the best of our knowledge, \emph{Freedom to Group} is the first framework to jointly refine local Gaussian geometry and slot-based object membership for instance segmentation directly from 3D intensity volumes.\\
\textbf{Our contributions are:}
\begin{itemize}
    \item We introduce a volumetric instance representation in which learned local Gaussian elements and their object memberships directly define continuous instance fields.
    \item We demonstrate improved instance recovery in nuclear microscopy and vertebral CT through comparisons with state-of-the-art methods, controlled experiments using the same encoder, and analyses of nuclear morphology and segmentation errors.
    \item We provide renderable object tokens for mask rendering on different voxel grids without re-encoding the image, with an optional extension to intensity reconstruction.
\end{itemize}

\section{Related Work}
\label{sec:related_work}
\begin{figure*}[!htbp]
\centering
\includegraphics[width=\textwidth]{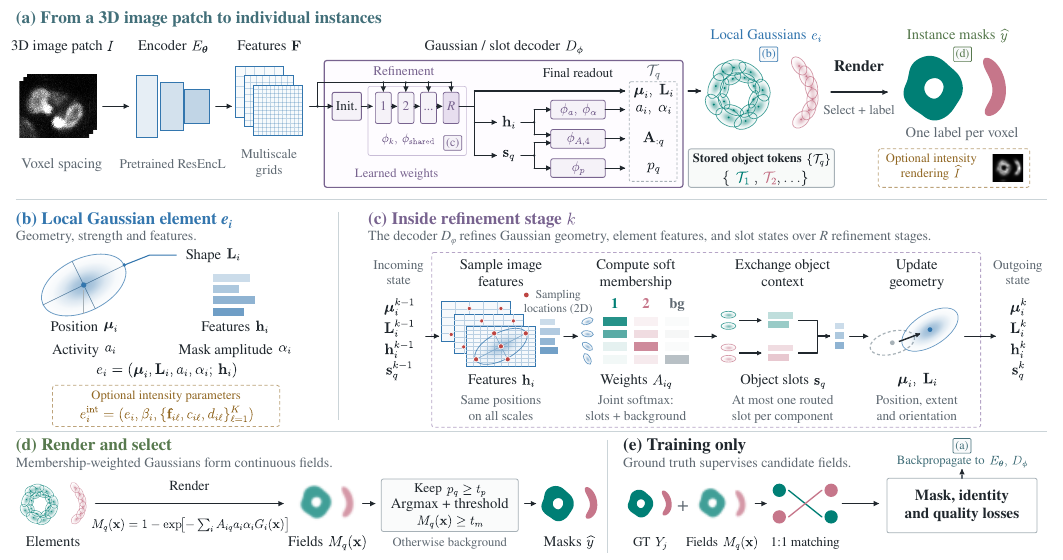}
\caption{\textbf{From a 3D image patch to Gaussian instance representations.}
(a) Encoder $E_{\boldsymbol\theta}$ and decoder $D_\phi$ predict Gaussian elements $e_i$, soft memberships $A_{iq}$, and quality scores $p_q$. Stored tokens $\{\mathcal T_q\}$ enable rendering without another network pass.
(b) Elements carry geometry $(\boldsymbol\mu_i,\mathbf L_i)$, activity $a_i$, mask amplitude $\alpha_i$, and features $\mathbf h_i$. Optional intensity extensions $e_i^{\mathrm{int}}$ (ochre) support reconstruction of the grayscale input image $I$.
(c) During $R$ iterative refinement stages, the decoder reuses image features $\mathbf F$ to refine geometry and memberships through context exchange between element features $\mathbf h_i$ and slot features $\mathbf s_q$ within each forward pass. Red points mark the same geometry-dependent sampling locations across scales (2D schematic).
(d) Membership-weighted Gaussians $G_i$ form continuous fields $M_q$. After selecting slots with $p_q\geq t_p$, each voxel takes the strongest retained field's label in $\widehat y$ if its value reaches $t_m$; otherwise, background.
(e) Training matches fields $M_q$ one-to-one to ground-truth masks $Y_j$ and backpropagates to $E_{\boldsymbol\theta}$ and $D_\phi$. Optional reconstruction compares $\widehat I$ with $I$.
Instance colors indicate dominant, not exclusive, membership.}
\label{fig:method}
\end{figure*}

\textbf{Cell and nuclear instance segmentation.}
Separating individual cells and nuclei requires methods that distinguish adjacent instances while preserving their individual shapes. Cellpose-SAM~\cite{pachitariu2025cellpose} and CellposeDINO~\cite{cellposeModels2026} use pretrained SAM~\cite{kirillov2023segment} and DINOv3~\cite{simeoni2025dinov3} backbones, respectively. Omnipose uses distance-field gradients to segment diverse cell morphologies, including elongated and branched bacteria~\cite{cutler2022omnipose}. For volumetric data, NucVerse3D predicts nuclear foreground probabilities and a 3D gradient field, grouping voxels by their convergence under gradient descent~\cite{vergara2026nucverse3d}. u-Segment3D constructs consensus 3D instances from orthogonal 2D predictions, either aggregating predicted flow fields or deriving gradients from instance masks~\cite{zhou2025universal}. Other approaches use different representations: EmbedSeg clusters learned spatial embeddings into instances~\cite{lalit2021embedseg}, while StarDist3D represents nuclei as star-convex polyhedra~\cite{weigert2020star}.
\\
\textbf{Object-centric grouping and mask prediction.}
Object-centric methods aggregate local features into object-level representations for instance segmentation. Slot Attention binds input features to object-centric slots through iterative competition and aggregation~\cite{locatello2020slot}. Mask2Former predicts masks by combining object-query embeddings with spatial image features~\cite{cheng2022mask2former}, while kMaX-DeepLab treats query-pixel interaction as a clustering process~\cite{yu2022kmax}. YOLACT assembles 2D instance masks as linear combinations of learned mask prototypes with instance-specific coefficients~\cite{bolya2019yolact}. Query-based grouping also extends to 3D point clouds. SPFormer predicts masks over superpoints, local groups of input points, using query-based attention~\cite{sun2022superpointtransformer3dscene}. Mask3D predicts instance masks from object queries and multiscale point-cloud features~\cite{schult2023mask3d}.
\\
\textbf{Continuous shape representations.}
Continuous representations model shapes as functions of spatial coordinates, providing an alternative to discrete voxel- or mesh-based descriptions. DeepSDF and Occupancy Networks represent 3D shapes through continuous signed-distance and occupancy functions, respectively~\cite{park2019deepsdf,mescheder2019occupancy}. Observation-conditioned priors regularize sparse implicit shape completion~\cite{bueschl2026observation}. Structured Implicit Functions (SIF) represent shapes as sums of learned local Gaussian elements~\cite{genova2019learning}. Local Deep Implicit Functions (LDIF) combine Gaussian support regions with local neural functions for shape reconstruction from meshes or depth observations~\cite{genova2020local}. For medical image segmentation, NISF represents anatomical labels as continuous functions of spatial coordinates~\cite{stolt2023nisf}. MetaSeg learns an initialization for an implicit network that predicts image intensities and segmentation labels, adapting it to an unseen image through intensity reconstruction at inference time~\cite{vyas2025fit}.\\
\textbf{Gaussian representations and grouping.} Gaussian primitives provide an explicit, spatially structured representation for reconstruction and segmentation. 3D Gaussian Splatting uses explicit Gaussian primitives for novel-view synthesis~\cite{kerbl2023gaussian}, while GaussianFormer predicts semantic occupancy from camera images~\cite{huang2024gaussianformer}. In medical imaging, Dannecker et al. reconstruct MRI volumes from slices~\cite{dannecker2025fast}, and GSToken learns geometric Gaussian tokens for semantic tumor segmentation from MRI volumes~\cite{li2026gstoken}. For camera-based scene understanding, Gaussian Grouping learns object identities using multi-view mask supervision~\cite{ye2024gaussiangrouping}. IQGS uses instance queries to segment reconstructed scenes represented by 2D Gaussian surface primitives~\cite{gao2026iqgs}. InstanceSplat and GroupForward predict instance-aware Gaussian scenes from multiple camera views in a feed-forward pass~\cite{jiang2026instancesplat,tian2026groupforward}. QAGaussian uses language-conditioned slots to select primitives within an existing Gaussian scene~\cite{wang2026beyond}.

While these existing methods provide flexible shape representations and mechanisms for instance grouping, preserving local shape detail while maintaining consistent object identity remains challenging. We address this by jointly learning local Gaussian geometry and object membership directly from 3D intensity volumes, using membership-weighted Gaussian elements to define continuous instance fields under volumetric mask supervision.

\section{Method}
\label{sec:method}
Given a 3D image patch $I$, encoder $E_{\boldsymbol\theta}$ combines a pretrained 3D backbone~\cite{harsy2026nnfoundation} with a convolutional branch for fine-scale detail to produce multiscale feature maps $\mathbf F=E_{\boldsymbol\theta}(I)$ (Fig.~\ref{fig:method}(a)). Using $\mathbf F$, voxel spacing, and image origin, decoder $D_\phi$ predicts local Gaussian elements $e_i$, soft memberships $A_{iq}$ in candidate instances represented by object slots $\mathbf s_q$, and slot quality scores $p_q$. Here, $\boldsymbol\theta$ and $\phi$ denote learned network weights. Membership-weighted Gaussian contributions define continuous instance fields $M_q$; quality-based selection and voxel-wise labeling yield the segmentation $\widehat y$ (Fig.~\ref{fig:method}(d)). Larger volumes are processed in overlapping patches whose predictions are assembled afterwards. Training uses ground-truth instance masks without Gaussian-element annotations (Fig.~\ref{fig:method}(e)).

\subsection{Local Shape Elements}
\label{sec:elements}
We represent object shapes using $N$ anisotropic Gaussian elements, each describing a local contribution rather than a complete instance (Fig.~\ref{fig:method}(b)). Voxel spacing and image origin define physical coordinates in $zyx$ order. Each Gaussian element $i$ is parameterized as
\begin{equation}
e_i=(\boldsymbol\mu_i,\mathbf L_i,a_i,\alpha_i;\,\mathbf h_i).
\label{eq:element}
\end{equation}
Here, $\boldsymbol\mu_i\in\mathbb R^3$ is its center, $\mathbf L_i\in\mathbb R^{3\times3}$ determines its extent and orientation, $a_i\in[0,1]$ is a continuous activity weight, $\alpha_i>0$ is its mask amplitude, and $\mathbf h_i$ is its internal feature vector. Activity $a_i$ weights both mask contributions and element-to-slot feature pooling; the separate amplitude $\alpha_i$ adjusts mask strength without directly changing pooling weights.
The feature vector $\mathbf h_i$ carries image appearance and object context for geometry and membership refinement (Sec.~\ref{sec:refinement}); it is not an intensity amplitude.
The lower-triangular matrix $\mathbf L_i$ has positive diagonal entries, giving a positive-definite covariance $\boldsymbol\Sigma_i=\mathbf L_i\mathbf L_i^\top$. At position $\mathbf x\in\mathbb R^3$, the Gaussian is
\begin{equation}
\begin{aligned}
\mathbf u_i(\mathbf x)
&=\mathbf L_i^{-1}(\mathbf x-\boldsymbol\mu_i),\\
G_i(\mathbf x)
&=\exp\!\left(-\tfrac12\|\mathbf u_i(\mathbf x)\|_2^2\right).
\end{aligned}
\label{eq:basis}
\end{equation}
The local coordinates $\mathbf u_i$ normalize offsets from the center by the element's shape. The resulting Gaussian has an ellipsoidal profile, peaking at one at $\boldsymbol\mu_i$ and decreasing outwards. Parameter bounds are specified in Supplementary Sec.~\ref{supp:geometry}.

\subsection{Decoder Refinement and Memberships}
\label{sec:refinement}
We represent $Q$ candidate instances by object-slot features $\mathbf s_q$~\cite{locatello2020slot}; $Q$ is a capacity limit, not a fixed output count. Decoder $D_\phi$ applies $R$ successive refinement stages within one forward pass ($R=4$ in the nuclear experiments). Each stage $k=1,\ldots,R$ performs all operations shown in Fig.~\ref{fig:method}(c). Membership prediction, context exchange, and geometry updates have stage-specific weights $\phi_k$, while feature transformations and activity prediction share weights $\phi_{\mathrm{shared}}$ across stages.
Elements are initialized around regular grid anchors and additional image-guided anchors selected using foreground and boundary predictions alongside spatial exploration. Initial element features $\mathbf h_i$ combine local image features and positional encodings; slots $\mathbf s_q$ combine learned embeddings with pooled image features. Initialization details are given in Supplementary Sec.~\ref{supp:geometry}.

At each stage, geometry determines sampling locations
\begin{equation}
\mathbf x_{i,\boldsymbol\delta}
=\boldsymbol\mu_i+\mathbf L_i\boldsymbol\delta,
\qquad \boldsymbol\delta\in\mathcal D,
\label{eq:sample}
\end{equation}
where $\mathcal D$ contains zero and the six signed unit coordinate vectors. Thus, samples lie at the center and at offsets given by the positive and negative columns of $\mathbf L_i$. We interpolate $\mathbf F$ at the same physical locations across feature scales (red points in Fig.~\ref{fig:method}(c)). Shared learned transformations fuse these samples and add an update to $\mathbf h_i$. Image feature maps remain fixed throughout the forward pass; sampling locations change with geometry.

After slot self-attention, learned projections map $\mathbf h_i$ and $\mathbf s_q$ to unit-normalized vectors $\bar{\mathbf h}_i$ and $\bar{\mathbf s}_q$. Their dot products give object logits; a scalar head on $\mathbf h_i$ supplies a background logit $\ell_{i,\mathrm{bg}}$. With temperature $\tau>0$,
\begin{equation}
\begin{aligned}
\ell_{iq}
&=\bar{\mathbf h}_i^\top\bar{\mathbf s}_q/\tau,\\
\mathbf A_{i,:}
&=\operatorname{softmax}
(\ell_{i1},\ldots,\ell_{iQ},\ell_{i,\mathrm{bg}}).
\end{aligned}
\label{eq:joint}
\end{equation}
Each row sums to one over instances and background; soft memberships allow an element to contribute to multiple instances.

For context exchange, element $i$ is routed to the slot with largest $A_{iq}$ if $1-A_{i,\mathrm{bg}}>A_{i,\mathrm{bg}}$. Slots pool routed features weighted by activity $a_i$, predicted from the current $\mathbf h_i$. Updated slot features $\mathbf s_q$ return object-level context to their routed elements, sharing evidence within each object. Background-routed elements receive a learned background vector. A geometry head maps the updated $\mathbf h_i$ to changes in the geometry parameters, determining the next stage's sampling locations. Discrete routing controls context exchange only, not the soft memberships used for rendering.

After the final stage, its membership module recomputes $\mathbf A$ from the updated $\mathbf h_i$ and $\mathbf s_q$. Readout heads predict activity $a_i$ and mask amplitude $\alpha_i$ from the final element features $\mathbf h_i$. A sigmoid head maps each slot feature $\mathbf s_q$ to quality score $p_q$, trained with IoU-based targets (Sec.~\ref{sec:training}). Figure~\ref{fig:method}(a) shows these readouts; Supplementary Sec.~\ref{supp:geometry} details the stage operations.

\subsection{Instance Rendering and Selection}
\label{sec:instances}
Using the final decoder outputs, we sum membership-weighted Gaussian contributions to obtain continuous instance fields (Fig.~\ref{fig:method}(d)):
\begin{equation}
\begin{aligned}
\rho_q(\mathbf x)
&=\sum_i A_{iq}a_i\alpha_iG_i(\mathbf x),\\
M_q(\mathbf x)
&=1-\exp[-\rho_q(\mathbf x)].
\end{aligned}
\label{eq:mask}
\end{equation}
Here, $G_i$ determines the spatial contribution through $(\boldsymbol\mu_i,\mathbf L_i)$, while $A_{iq}$ assigns its weight to instance $q$. The field $M_q$ takes values between zero and one; it is not yet a discrete instance label.

At inference, the quality threshold $t_p$ removes low-scoring candidates, retaining $\mathcal Q=\{q:p_q\geq t_p\}$. We evaluate their fields $M_q$ at output voxel locations. Each voxel receives the label of the strongest retained field if its value reaches the mask threshold $t_m$; otherwise, it is background. Quality scores $p_q$ select slots but do not rescale $M_q$. Slots receiving no foreground voxels are omitted. The resulting voxel-wise labels $\widehat y$ are exclusive even though Gaussian memberships $A_{iq}$ remain soft.

\subsection{Training}
\label{sec:training}
Training supervises candidate fields $M_q$ before quality filtering and voxel-wise label assignment (Fig.~\ref{fig:method}(e)). Hungarian matching~\cite{kuhn1955hungarian} assigns ground-truth instance masks $Y_j$ one-to-one to fields $M_q$ using Dice and class-balanced binary cross-entropy (BCE) costs evaluated at sampled annotated locations. Matched fields receive the corresponding losses $\mathcal L_{\mathrm D}$ and $\mathcal L_{\mathrm B}$.
Quality loss $\mathcal L_q$ applies BCE to the predicted scores $p_q$. For each matched pair $(q,j)$, its target is the detached IoU between $M_q$ thresholded at $0.5$ and $Y_j$, computed before competition between instances. Unmatched candidates assessed in annotated regions receive zero quality targets.

Identity loss $\mathcal L_{\mathrm{id}}$ favors the matched density $\rho_q$ over competing instance densities at annotated foreground locations. Coverage loss $\mathcal L_{\mathrm{cov}}$ applies Dice and BCE to the combined foreground field $1-\exp(-\sum_q\rho_q)$ and the union of annotated masks. Overlap loss $\mathcal L_{\mathrm{ov}}$ penalizes overlapping field interiors rather than small Gaussian tails. The segmentation objective is
\begin{equation}
\begin{aligned}
\mathcal L_{\mathrm{main}}
&=\lambda_{\mathrm D}\mathcal L_{\mathrm D}
 +\lambda_{\mathrm B}\mathcal L_{\mathrm B}
 +\lambda_q\mathcal L_q\\
&\quad+\lambda_{\mathrm{id}}\mathcal L_{\mathrm{id}}
 +\lambda_{\mathrm{cov}}\mathcal L_{\mathrm{cov}}
 +\lambda_{\mathrm{ov}}\mathcal L_{\mathrm{ov}}
 +\mathcal L_{\mathrm{aux}},
\end{aligned}
\label{eq:total}
\end{equation}
where the $\lambda$ coefficients weight the terms. $\mathcal L_{\mathrm{aux}}$ collects additional losses, including supervision of intermediate memberships $\mathbf A$ and the convolutional detail branch of $E_{\boldsymbol\theta}$, quality ranking, and consistency across overlapping patches. Supplementary Sec.~\ref{supp:supervision} details the losses, sampling, and coefficients. Gradients through the renderer and prediction heads update $\boldsymbol\theta$ and $\phi$; discrete matching and routing decisions are not differentiated.

\subsection{Object Tokens and Rendering}
\label{sec:tokens}
For each retained slot $q\in\mathcal Q$, an object token $\mathcal T_q$ stores its membership column $\mathbf A_{:q}$ and quality score $p_q$ (Fig.~\ref{fig:method}(a)). All tokens share the Gaussian parameters $\{(\boldsymbol\mu_i,\mathbf L_i,a_i,\alpha_i)\}_{i=1}^{N}$, stored once per patch. Membership columns are stored without renormalization. Metadata records coordinates, image support, slot identities, and rendering rules (Supplementary Sec.~\ref{supp:export}).
Together, these stored quantities suffice to evaluate $M_q$ through Eq.~\ref{eq:mask} on different voxel grids within the observed region, without the input image $I$, features $\mathbf F,\mathbf h_i,\mathbf s_q$, or another network pass. Individual fields $M_q$ can be evaluated separately; reproducing voxel labels $\widehat y$ requires comparison among all retained fields as in Sec.~\ref{sec:instances}. Finer grids sample the same continuous prediction; they add no image information.

\subsection{Optional Image Reconstruction}
\label{sec:reconstruction}
Nuclear fluorescence patterns, such as DAPI-stained chromatin, contain information beyond instance shape. To encode image appearance alongside geometry, an optional variant adds intensity readouts to decoder $D_\phi$.
From the final element features $\mathbf h_i$, these readouts predict intensity amplitudes $\beta_i$, frequency vectors $\mathbf f_{i\ell}$, and coefficients $c_{i\ell},d_{i\ell}$ for $\ell=1,\ldots,K$ (Fig.~\ref{fig:method}(b)). These parameters define a local modulation $T_i(\mathbf x)$ defined in \eqref{supp:eq:modulation} using $K$ sine--cosine pairs in coordinates $\mathbf u_i(\mathbf x)$, capturing intensity variation within each Gaussian. The products $G_iT_i$ form Gabor-like components (Supplementary Sec.~\ref{supp:reconstruction}). A separate decoder head maps pooled coarse-scale encoder features from $\mathbf F$ to a patch-level background $b$. The reconstructed image is
\begin{equation}
\widehat I(\mathbf x)
=b+\sum_{i=1}^{N}a_i\beta_iG_i(\mathbf x)T_i(\mathbf x).
\label{eq:image}
\end{equation}
All $N$ Gaussian elements can contribute, independently of object memberships $A_{iq}$. Here, $\beta_i$ scales image-intensity contributions, whereas $\alpha_i$ controls mask contributions.

Training adds $\lambda_{\mathrm{img}}\mathcal L_{\mathrm{img}}$ to Eq.~\ref{eq:total}, where $\mathcal L_{\mathrm{img}}$ is a sampling-weighted Huber loss between $\widehat I$ and $I$, supervising the intensity parameters and shared geometry. These additional heads and the reconstruction loss are absent from the main mask-only model. Storing $\beta_i,\mathbf f_{i\ell},c_{i\ell},d_{i\ell}$ and $b$ with the shared Gaussian parameters enables intensity rendering without $\mathbf h_i$ or another network pass.

\section{Experiments}
\label{sec:experiments}
\begin{table*}[!htbp]
\centering
\caption{\textbf{Nuclear instance segmentation.} Cohort columns report F1 / PQ (\%) pooled within each cohort; Overall is their unweighted mean. Mouse and Zebrafish are NucMM subsets. T: task-trained; FT: fine-tuned; PT: public pretrained weights. Ours and Direct masks use a pretrained encoder.
\textbf{\underline{Best}}, \underline{second-best}.}
\label{tab:nuclei-full-width}
\begingroup\small
\setlength{\tabcolsep}{2pt}
\renewcommand{\arraystretch}{1.05}
\begin{tabular*}{\textwidth}{@{\extracolsep{\fill}}lcrrrrr@{}}
\toprule
Method & Weights & Overall & In-house & Mouse & Zebrafish & C.~elegans \\
\midrule
\textbf{Freedom to Group (ours)} & T & \textbf{\underline{86.34}}\,/\,\textbf{\underline{68.25}} & \textbf{\underline{78.81}}\,/\,\textbf{\underline{62.06}} & \textbf{\underline{89.45}}\,/\,\textbf{\underline{73.37}} & \textbf{\underline{94.74}}\,/\,\textbf{\underline{77.40}} & 82.35\,/\,60.18 \\
Direct masks & T & 59.00\,/\,45.72 & 58.41\,/\,45.34 & \underline{84.06}\,/\,\underline{68.36} & 65.71\,/\,50.63 & 27.82\,/\,18.58 \\
Cellpose-SAM & FT & 83.00\,/\,64.89 & 73.62\,/\,59.45 & 79.78\,/\,62.03 & 94.19\,/\,74.78 & \underline{84.43}\,/\,\textbf{\underline{63.29}} \\
CellposeDINO & FT & \underline{84.05}\,/\,\underline{65.91} & \underline{74.67}\,/\,\underline{60.29} & 82.76\,/\,64.81 & \underline{94.49}\,/\,\underline{75.57} & 84.28\,/\,\underline{62.99} \\
NucVerse3D & FT & 67.82\,/\,52.26 & 67.38\,/\,53.97 & 34.72\,/\,21.13 & 85.53\,/\,72.74 & 83.64\,/\,61.20 \\
EmbedSeg & T & 42.70\,/\,31.30 & 53.17\,/\,39.07 & 37.27\,/\,28.31 & 77.93\,/\,56.39 & 2.43\,/\,1.42 \\
Omnipose & T & 63.03\,/\,48.65 & 66.01\,/\,50.49 & 56.38\,/\,38.50 & 82.21\,/\,68.92 & 47.54\,/\,36.69 \\
u-Segment3D & FT & 65.97\,/\,46.83 & 65.55\,/\,48.34 & 60.14\,/\,40.64 & 70.08\,/\,46.62 & 68.11\,/\,51.72 \\
\midrule
Cellpose-SAM & PT & 69.02\,/\,49.57 & 31.55\,/\,24.28 & 70.42\,/\,50.57 & 90.03\,/\,61.91 & 84.08\,/\,61.52 \\
CellposeDINO & PT & 69.39\,/\,47.73 & 38.28\,/\,30.04 & 72.19\,/\,47.30 & 84.05\,/\,53.70 & 83.04\,/\,59.87 \\
NucVerse3D & PT & 70.57\,/\,54.12 & 58.66\,/\,46.33 & 73.83\,/\,58.36 & 65.12\,/\,49.40 & \textbf{\underline{84.67}}\,/\,62.40 \\
u-Segment3D & PT & 42.83\,/\,30.13 & 46.71\,/\,35.21 & 7.94\,/\,4.81 & 64.17\,/\,43.71 & 52.50\,/\,36.79 \\
\bottomrule
\end{tabular*}
\endgroup
\end{table*}

\subsection{Experimental Setup}
\noindent\textbf{Nuclear segmentation datasets.}
Our nuclear training set contains 25,729 instance annotations in total, combining in-house microscopy, including bone marrow, with public NucVerse3D, C.~elegans, NucMM, and Whole Mouse Brain data~\cite{vergara2026nucverse3d,long2009digital,lin2021nucmm,mathis2024wholebrain}. Across the nuclear datasets, native voxel spacings range from approximately $0.03$ to $5.26\,\mu\mathrm{m}$, with isotropic and anisotropic sampling. Validation uses 2,641 annotations: 883 from in-house bone marrow and 1,758 from public liver images. It includes both held-out scans and spatially non-overlapping regions of scans represented in training. The in-house test cohort comprises 1,119 eligible nuclei from three bone-marrow scans held out from training and validation. The scans were randomly selected from a predefined pool before annotation. Public testing uses 12,351 annotations: 3,761 from C.~elegans, 663 from NucMM mouse, and 7,927 from NucMM zebrafish.

\noindent\textbf{Evaluation protocol.}
We evaluate final nuclear instance masks on each region's original voxel grid after assembling patch predictions. All methods use the same regions and eligibility criteria: visible annotated volume of at least $0.72\,\mu\mathrm{m}^3$ and bounding-box extents of at least $1.0\,\mu\mathrm{m}$ in $z$ and $0.3\,\mu\mathrm{m}$ in both $x$ and $y$. Eligible boundary-truncated nuclei are included in all four cohorts; morphology analyses use only fully observed nuclei. Voxels of excluded annotations are ignored, not treated as background.

Predicted and ground-truth instances are matched one-to-one using an IoU threshold of 0.5. Unmatched predictions and annotations count as false positives and false negatives, respectively. We report precision, recall, instance F1, and PQ~\cite{kirillov2019panoptic}. Within each cohort, PQ equals F1 times the mean IoU of matched instances. We pool true positives, false positives, false negatives, and matched IoU sums within each cohort, then average the cohort scores equally. We use validation PQ for checkpoint selection.

\noindent\textbf{Training and inference.}
For our nuclear model, we normalize each source image using its 1st and 99th intensity percentiles and clip intensities to $[0,1]$, preserving the native voxel grid. We initialize the ResEncL backbone with nnFoundation weights~\cite{harsy2026nnfoundation} and train the remaining components from scratch. Training uses nominal $96\times384\times384$-voxel cores ($zyx$) with an eight-voxel context margin per side, $R=4$ decoder stages, and $Q=1{,}024$ object slots per patch. We match instances across overlapping predictions to assemble the full-region segmentation.

\noindent\textbf{Compared methods.}
We compare against Cellpose-SAM, CellposeDINO, NucVerse3D, and u-Segment3D using both public pretrained weights and versions fine-tuned on our training annotations~\cite{pachitariu2025cellpose,cellposeModels2026,vergara2026nucverse3d,zhou2025universal}. EmbedSeg and Omnipose are trained from scratch on the same annotations in their 3D configurations~\cite{lalit2021embedseg,cutler2022omnipose}. Training and inference settings are method-specific.
To compare Gaussian-based and direct voxel-mask prediction, we implement a Mask2Former-inspired 3D decoder~\cite{cheng2022mask2former} with the same image encoder, pretrained encoder initialization, and number of object queries as our model. This direct-mask control compares the decoder designs together with their respective supervision.

\noindent\textbf{Morphology analysis.}
We define overlapping morphology groups, including tunnel candidates, from physical-space shape descriptors and 3D topology of fully observed ground-truth nuclei in the in-house test cohort (Supplementary Sec.~\ref{supp:morphology-definitions}, Table~\ref{supp:morphology}). Within each group, we report instance recall, retaining the image-level one-to-one matches.

We also report split and merge involvement as percentages of all eligible in-house nuclei. A prediction and an annotation are linked when their intersection covers at least half of the smaller mask. A split links one annotation to multiple predictions; a merge links one prediction to multiple annotations. These overlap associations are separate from the one-to-one matches used for segmentation scores.

\subsection{Nuclear Instance Segmentation}
\begin{figure*}[!htbp]
\centering
\includegraphics[width=0.79\textwidth]{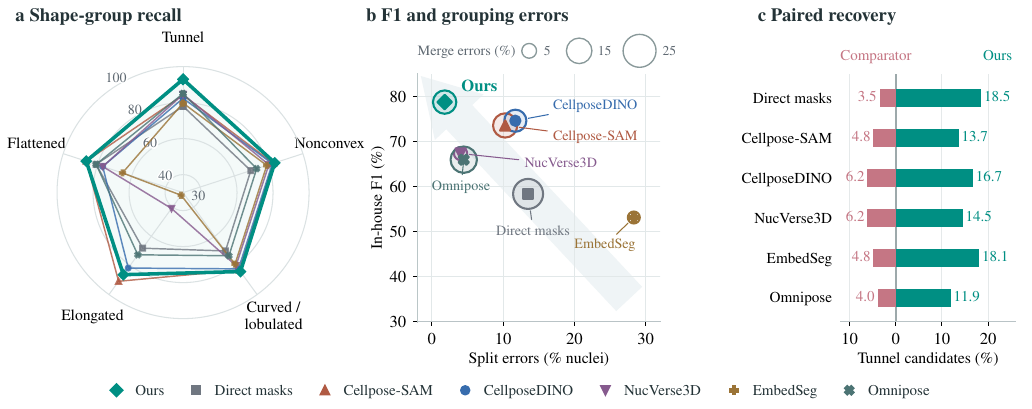}
\caption{\textbf{Instance recovery and grouping.}
(a) Recall in five overlapping morphology groups of fully observed in-house nuclei (radial range: 30--100\%).
(b) F1 versus the percentage of nuclei involved in split errors; circle area encodes the percentage involved in merge errors. Errors are identified from overlaps between predicted and ground-truth instances.
(c) Paired recovery of fully observed tunnel candidates: percentages of all 227 recovered only by ours or only by the comparator. }
\label{fig:shape-quality}
\end{figure*}

\label{sec:nuclear_results}
Freedom to Group ranks first in F1 and PQ on three of four nuclear test cohorts and in their unweighted mean (Table~\ref{tab:nuclei-full-width}). Compared with fine-tuned CellposeDINO, the strongest baseline by mean F1 and PQ, it gains 2.29 and 2.34 percentage points, respectively. On held-out bone marrow, the gains are 4.14 F1 and 1.77 PQ percentage points. On C.~elegans, NucVerse3D leads in F1 and Cellpose-SAM in PQ. Our model also outperforms the same-encoder direct-mask control in both metrics on every cohort.

\noindent\textbf{Recovery of irregular nuclei.}
\label{sec:morphology}
Freedom to Group achieves higher instance recall than the direct-mask control in all five morphology groups (Fig.~\ref{fig:shape-quality}(a)). Among 227 fully observed tunnel candidates, it recovers 211 (93.0\%), compared with 193 (85.0\%) for Omnipose and 177 (78.0\%) for the direct-mask control. In the paired comparison, ours recovers 27 candidates missed by Omnipose, and Omnipose nine missed by ours (Fig.~\ref{fig:shape-quality}(c)).

\noindent\textbf{Fragmentation and merging.}
On bone marrow, the higher instance scores accompany a reduction in split involvement from 11.71\% to 1.79\%, while merge involvement increases from 11.26\% to 12.60\%. Our method thus combines the highest F1 with the lowest split involvement among the methods in Fig.~\ref{fig:shape-quality}(b). The direct-mask control has higher split (13.49\%) and merge (20.73\%) involvement.

\subsection{Ablations and Controls}
\label{sec:ablations}
\begin{table}[!htbp]
\centering
\caption{\textbf{Nuclear validation controls.}
F1/PQ (\%), equal source-scan means. Blocks (top to bottom): 60k, 60k, and 30k updates. Fixed centers alter coverage; R0 alters capacity and pretraining. Direct masks share our encoder but differ in decoder and supervision;``+ quality'' replaces binary objectness targets with mask IoU and adds a ranking loss (Supplementary Sec.~\ref{supp:direct}). Ownership variants share a 40k checkpoint; soft ownership repeats the intensity-reconstruction reference.}
\label{tab:ablations}
\small
\setlength{\tabcolsep}{3pt}
\begin{tabular*}{\columnwidth}{@{\extracolsep{\fill}}lcc@{}}
\toprule
Configuration & F1 $\uparrow$ & PQ $\uparrow$ \\
\midrule
\textbf{Freedom to Group (ours)} & 83.7 & 68.8 \\
+ intensity reconstruction      & 83.4 & 68.6 \\
Fixed centers                   & 73.9 & 53.1 \\
R0 encoder, from scratch         & 79.7 & 64.4 \\
Direct masks                    & 61.4 & 50.1 \\
\midrule
Soft final ownership             & 83.4 & 68.6 \\
Hard final ownership             & 83.4 & 68.2 \\
\midrule
\textbf{Freedom to Group (ours)}
    & 82.7 & 67.5 \\
No object-slot feedback
    & 80.1 & 65.4 \\
Direct masks
    & 47.0 & 36.9 \\
Direct masks + quality
    & 53.6 & 42.5 \\
\bottomrule
\end{tabular*}
\end{table}

Table~\ref{tab:ablations} compares nuclear validation controls. Learned Gaussian positions substantially improve F1 and PQ over fixed anchors. Adding intensity reconstruction enables appearance rendering from the same Gaussian geometry while retaining similar segmentation performance. Qualitative reconstruction results are shown in Supplementary Sec.~\ref{supp:reconstruction}. The smaller R0 encoder performs worse. At 30k, object-slot feedback adds 2.69 F1 and 2.17 PQ percentage points, with similar foreground Dice (90.16\% with versus 90.33\% without feedback).

At 60k, our model and the direct-mask control achieve similar foreground Dice (90.53\% versus 90.20\%), despite substantially different instance F1. Split involvement is lower with our model (3.11\% versus 23.79\%), as is merge involvement (5.23\% versus 7.43\%). The difference therefore concerns recovery of separate instances, not merely foreground coverage.

\subsection{Segmentation beyond Nuclear Microscopy}
\label{sec:other_domains}
\begin{table}[!htbp]
\centering
\caption{\textbf{Additional volumetric tasks.} Scores in \% (higher is better); best in \textbf{bold}. F1/PQ at IoU 0.5. VerSe: patient means (113 test scans, 110 patients); ParticleSeg3D: mean over 13 test samples; MitoEM: full Human/Rat validation volumes.}
\label{tab:domains-compact}
\small
\setlength{\tabcolsep}{3pt}
\begin{tabular*}{\columnwidth}{@{\extracolsep{\fill}}llccc@{}}
\toprule
Task & Method & F1 & PQ & Dice \\
\midrule
VerSe         & Ours             & \textbf{96.4} & 75.6          & 88.4          \\
              & Direct masks     & 74.2          & 57.5          & 88.4          \\
              & TotalSegmentator & 90.1          & \textbf{76.1} & \textbf{91.5} \\
\midrule
ParticleSeg3D & Ours             & 75.5          & 61.1          & --            \\
              & ParticleSeg3D    & \textbf{83.7} & \textbf{70.7} & --            \\
\midrule
MitoEM (val)  & Ours             & \textbf{86.7} & \textbf{73.9} & --            \\
              & MitoNet          & 82.6          & 68.8          & --            \\
\bottomrule
\end{tabular*}
\end{table}

\begin{table}[!htbp]
\centering
\caption{\textbf{MSSEG-2016 test set.} Scan means over 37 lesion-positive scans~\cite{commowick2021multiple}. F1$_\mathrm{L}$, R$_\mathrm{L}$, P$_\mathrm{L}$: lesion F1, recall, precision; SD: mean surface distance (mm); other scores in \%. Ours uses the MNI152 template space; published results computed in native space~\cite{commowick2018objective}. Lesions $<3$\,mm$^3$ are ignored; detection requires 10\% overlap. \textbf{\underline{Best}}/\underline{second} }
\label{tab:msseg2016}
\begingroup\small
\setlength{\tabcolsep}{1.5pt}
\renewcommand{\arraystretch}{1.05}
\begin{tabular*}{\columnwidth}{@{\extracolsep{\fill}}lrrrrr@{}}
\toprule
Method & F1$_\mathrm{L}$ $\uparrow$ & Dice $\uparrow$ & R$_\mathrm{L}$ $\uparrow$ & P$_\mathrm{L}$ $\uparrow$ & SD $\downarrow$ \\
\midrule
\textbf{Freedom to Group (ours)} & \textbf{\underline{60.6}} & \underline{58.7} & \underline{61.8} & \underline{66.4} & \textbf{\underline{0.94}} \\
\midrule
\multicolumn{6}{@{}l@{}}{\emph{Published native-space results}} \\
T3 Doyle \etal & 36.0 & 48.9 & 43.8 & 40.8 & 1.89 \\
T6 McKinley \etal & 38.6 & \textbf{\underline{59.1}} & 49.0 & 38.5 & 1.04 \\
T8 Roura \etal & 45.1 & 57.2 & 37.2 & \textbf{\underline{66.9}} & 1.54 \\
T12 Valverde \etal & \underline{49.0} & 54.1 & \textbf{\underline{63.1}} & 54.3 & \underline{1.01} \\
T13 Vera-Olmos \etal & 41.0 & 52.1 & 41.3 & 51.3 & 3.46 \\
\bottomrule
\end{tabular*}
\endgroup
\end{table}

We evaluate separately trained models on additional volumetric tasks (Table~\ref{tab:domains-compact}). On VerSe~\cite{sekuboyina2021verse}, Freedom to Group achieves higher instance F1 than TotalSegmentator~\cite{wasserthal2023totalsegmentator} (96.38\% versus 90.06\%), while TotalSegmentator achieves higher PQ and Dice. The direct-mask control reaches 74.23\% instance F1 despite nearly identical foreground Dice (88.36\% versus our 88.39\%), showing that similar foreground coverage can yield substantially different instance recovery. On MitoEM~\cite{wei2020mitoem}, our model achieves 86.70\% F1 and 73.90\% PQ, averaged over the full Human and Rat validation volumes, compared with 82.61\% and 68.79\% for MitoNet~\cite{conrad2023mitonet}. On ParticleSeg3D~\cite{gotkowski2023particleseg}, it reaches 75.49\% F1 on micro-CT particles, although the task-specific baseline achieves higher F1 and PQ. On MSSEG-2016, our model achieves 60.6\% lesion-wise F1 and 58.7\% Dice (Table~\ref{tab:msseg2016}). Published challenge results~\cite{commowick2018objective} provide context rather than a same-grid comparison: our predictions are evaluated in MNI space, whereas challenge entries use native space.

\subsection{Renderable Object Representations}
\label{sec:renderable_results}
\begin{figure}[!htbp]
\centering
\includegraphics[width=0.75\columnwidth]{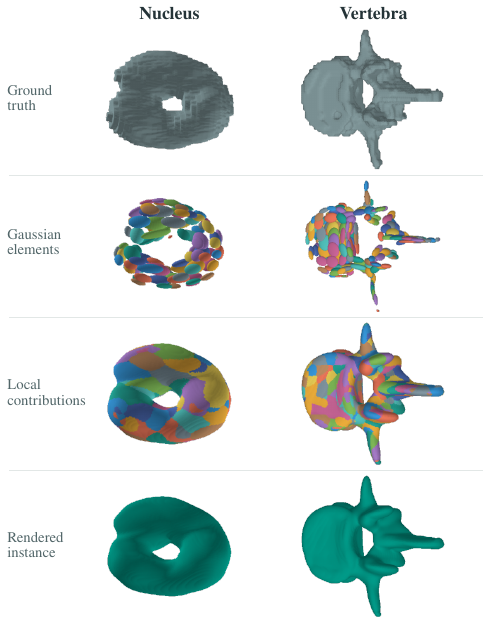}
\caption{\textbf{Local elements form volumetric instances.}
Validation examples from in-house nuclear microscopy and VerSe, using the respective task-trained models. Down each column: reference, learned Gaussian ellipsoids, the instance field colored by its largest weighted local contribution, and the same field in one color.}
\label{fig:gaussian-components}
\end{figure}

Figure~\ref{fig:gaussian-components} shows how learned local Gaussian elements form a nucleus and a vertebra. The predicted instances and their component contributions are rendered from the network outputs, without fitting to the reference masks. Dominant slots account for 99.66\% of retained foreground assignment mass, weighted by $a_i\alpha_i$, over 50 validation patches of the mask-only model (Supplementary Sec.~\ref{supp:concentration}). This coefficient-based statistic measures assignment concentration, not spatial mask overlap. For six nuclear image patches, stored tokens reproduce the original predicted labels exactly. We also render their continuous fields on coarser, finer, and anisotropic grids without re-encoding the image or interpolating label masks.

\section{Discussion and Limitations}
\label{sec:discussion_and_limitations}
The nuclear results indicate improved instance recovery beyond foreground coverage, making the representation relevant when fragmentation limits object counting or morphological measurements. Compared with fine-tuned CellposeDINO, improved bone-marrow F1 accompanies fewer split-involved nuclei but slightly more merge-involved ones.

We hypothesize that grouping spatially extended elements helps maintain instance identity: each Gaussian couples its contribution across a region adapted to local shape, while slots group these regions into objects. Compared with dense voxel embeddings~\cite{lalit2021embedseg}, fewer local units may need coherent grouping.

Separately trained models extend applicability beyond microscopy, but transfer without retraining remains untested. Large-volume inference still requires dense image features and patch assembly. The smaller-encoder comparison changes both capacity and pretraining, leaving the accuracy--cost trade-off unresolved.

\section{Conclusion}
\label{sec:conclusion}
We introduced Freedom to Group, representing volumetric instances as groups of adaptable local Gaussian elements with a shared identity. It improves nuclear instance recovery and reduces bone-marrow fragmentation, with separately trained models demonstrating applicability beyond microscopy. Stored tokens enable continuous-field rendering on different voxel grids without re-encoding the image. Gaussian counts remain governed by a predefined budget rule, and downstream token utility is not yet evaluated. Promising directions include content-adaptive Gaussian allocation and learning directly from object tokens, combining shape with appearance encoded by the optional reconstruction variant.

\section*{LLM Usage Statement}
The authors identified the research problem and developed the core methodological idea. OpenAI Codex and Anthropic Claude assisted with implementation, experimentation and analysis, literature review, figure preparation, and manuscript drafting and revision under author direction. The authors take full responsibility for the work.

{
    \fontsize{8.5pt}{10pt}\selectfont
    \bibliographystyle{ieeenat_fullname}
    \bibliography{main}
}

\clearpage
\setcounter{section}{0}
\setcounter{subsection}{0}
\setcounter{subsubsection}{0}
\setcounter{equation}{0}
\setcounter{figure}{0}
\setcounter{table}{0}
\renewcommand{\thesection}{S\arabic{section}}
\renewcommand{\thesubsection}{\thesection.\arabic{subsection}}
\renewcommand{\theequation}{S\arabic{equation}}
\renewcommand{\thefigure}{S\arabic{figure}}
\renewcommand{\thetable}{S\arabic{table}}
\renewcommand{\theHsection}{supp.\arabic{section}}
\renewcommand{\theHsubsection}{\theHsection.\arabic{subsection}}
\renewcommand{\theHsubsubsection}{\theHsubsection.\arabic{subsubsection}}
\renewcommand{\theHequation}{supp.\arabic{equation}}
\renewcommand{\theHfigure}{supp.\arabic{figure}}
\renewcommand{\theHtable}{supp.\arabic{table}}
\maketitlesupplementary
\section{Implementation Details}
\label{supp:implementation}

We specify the parameterization, supervision, and whole-region inference used in the experiments, followed by control configurations and rendering examples. Unless stated otherwise, settings refer to the mask-only nuclear model.

\begin{figure*}[t]
\centering
\includegraphics[width=\textwidth]{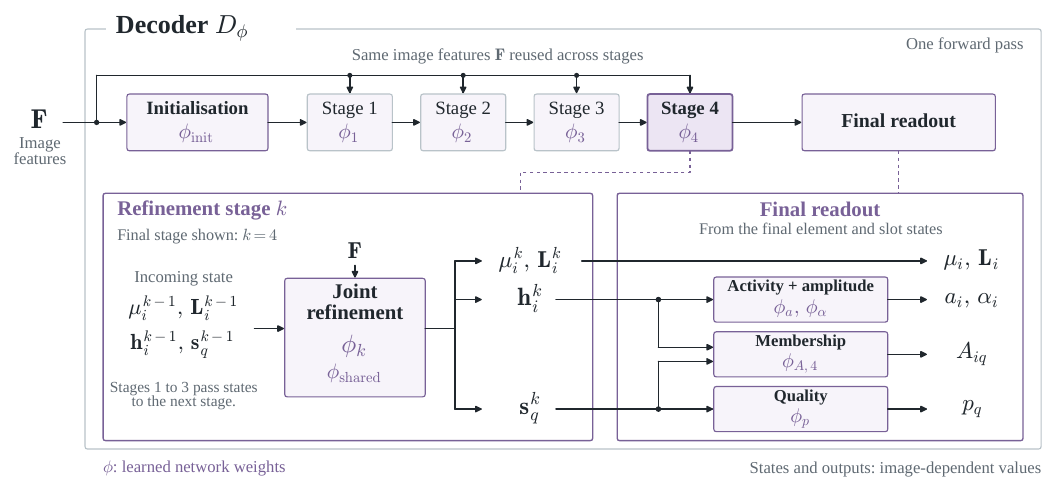}
\caption{\textbf{Decoder stages and parameter readout.}
The decoder $D_\phi$ initializes element and slot states from image features $\mathbf F$ and refines them through four successive stages within one forward pass.
The enlarged final stage uses stage-specific weights $\phi_k$ and shared weights $\phi_{\mathrm{shared}}$; dashed guides indicate the enlarged blocks.
Final geometry $(\boldsymbol\mu_i,\mathbf L_i)$ is forwarded directly, while element features $\mathbf h_i$ and slot features $\mathbf s_q$ determine activity $a_i$, mask amplitude $\alpha_i$, memberships $A_{iq}$, and quality scores $p_q$ through the illustrated readouts.
Activity readout shares weights with refinement; membership readout reuses the final stage's membership module.
Violet symbols denote learned weights; states and predictions are image-dependent.
Auxiliary initialization inputs are omitted.}
\label{supp:decoder-stage-sketch}
\end{figure*}

\paragraph{Decoder overview.}
Geometry and membership are refined within one forward pass, without per-image fitting (Fig.~\ref{supp:decoder-stage-sketch}):
\begin{enumerate}[leftmargin=*,nosep]
\item Encode the image once and initialize Gaussian elements and object slots.
\item At each of four stages, sample image features using current geometry, update component features, apply slot self-attention, and recompute memberships. Pool routed, activity-weighted features into slots, then return slot or background context to update components and geometry.
\item Recompute final memberships and query scores. Render retained instance fields and assign each foreground voxel to its strongest field.
\end{enumerate}

\subsection{Geometry and Membership}
\label{supp:geometry}
Let $\mathbf o$ denote the physical center of voxel zero and $\mathbf d$ the voxel spacing, both in $zyx$ order. Voxel index $\mathbf v$ has coordinate $\mathbf o+\mathbf d\odot\mathbf v$. Gaussian centers and shape matrices use this physical coordinate system; anisotropic sampling is not treated as isotropic geometry.

\paragraph{Bounded local geometry.}
Each element has an anchor $\mathbf c_i$, a physical cell size $\mathbf r_i$, and nine unconstrained geometry outputs. Three outputs $\mathbf z_i$ determine its center,
\begin{equation}
\boldsymbol\mu_i=\mathbf c_i+0.75\,\mathbf r_i\odot\tanh\mathbf z_i.
\end{equation}
Three further outputs $\mathbf t_i$ give the positive diagonal of $\mathbf L_i$:
\begin{equation}
\mathbf l_i=0.25\,\mathbf d+0.75\,\mathbf r_i\odot\sigma(\mathbf t_i).
\end{equation}
The three lower off-diagonal entries are $0.5\tanh(v_{ij})$ times the diagonal entry of their row. This bounds shear and keeps $\mathbf L_i\mathbf L_i^\top$ positive definite. Each decoder stage adds half its predicted update to the unconstrained geometry outputs. Activity uses a sigmoid with a $10^{-6}$ numerical margin; mask amplitude uses the same bounded sigmoid scaled by eight.

\paragraph{Element budget.}
For input shape $\mathbf n$, including context and alignment padding, the coarse grid has dimensions $g_a=\max(g_a^{\min},\lceil n_a/16\rceil)$, with $\mathbf g^{\min}=(8,16,16)$. Two children share each anchor. The detail grid has stride $\mathbf s=(2,4,4)$, giving the total allocation
\begin{equation}
N=2\prod_a g_a+\min\!\left(4096,\prod_a\lceil n_a/s_a\rceil\right).
\end{equation}
The nominal $96\times384\times384$ core with an eight-voxel context margin gives a $112\times400\times400$ input and 14,096 elements; an $80\times80\times80$ input allocates 8,192. These are allocated entries, including unsupported elements whose activity is zero. The detail branch reserves 25\% of its budget for score-independent exploration and ranks the remaining candidates by $p_{\mathrm{fg}}(0.7+0.3p_{\mathrm{boundary}})$. Local features are sampled at the center and at the six signed columns of $\mathbf L_i$.

\paragraph{Joint foreground--background competition.}
Let $\phi(\mathbf h_i)$ and $\psi(\mathbf s_q)$ each apply layer normalization, a linear projection, and then unit normalization. The object and background logits are
\begin{equation}
\begin{aligned}
\ell_{iq}&=\phi(\mathbf h_i)^\top\psi(\mathbf s_q)/0.07,\\
\ell_{i,\mathrm{bg}}&=\log Q+c^{(k)}-g^{(k)}(\mathbf h_i),
\end{aligned}
\end{equation}
where $g^{(l)}$ is a learned scalar head. A joint softmax over these logits produces the memberships. There is no distance penalty between a Gaussian center and an object-slot position.

The nuclear configuration uses fixed offsets $c^{(l)}=(0.51268,0.27008,0.17414,0.51899)$, retained unchanged in the mask-only model. The calibration recipe uses 12 training-patch draws at initialization, with a frozen pretrained encoder and newly initialized task heads. It matches the factorized reference's mean foreground probability over supported elements, rather than the annotated foreground fraction. For affinity logits $\ell_{iq}$ and foreground logits $f_i$, the layer-local scalar solve is
\begin{equation}
\begin{split}
\operatorname{mean}_{i\in V}\sigma\!\left(\operatorname{LSE}_q\ell_{iq}-\log Q+f_i-c\right)\\
=\operatorname{mean}_{i\in V}\sigma(f_i),
\end{split}
\end{equation}
where $V$ contains supported elements. After 64-step bisection for the local offsets, a final-output correction adjusts only the fourth offset, using identical encoded features and random states for both parameterizations. The fourth offset also applies when final memberships are recomputed.

For feature exchange, foreground components are routed to their largest foreground membership. Pooling sums activity-weighted component features and divides by the number of routed components. A residual slot update is additionally scaled by mean activity, so an empty group receives no component update. Layer-normalized slot context is then returned to its routed components. Background-routed components receive a learned background vector. This routing does not harden the memberships used for mask rendering.

\begin{table}[t]
\centering\small
\caption{\textbf{Nuclear model and training settings.} Spatial tuples follow $zyx$. Core dimensions are nominal settings before source-dependent patch handling.}
\label{supp:settings}
\begin{tabularx}{\columnwidth}{@{}Yr@{}}
\toprule
Setting & Value\\\midrule
Decoder stages / heads / feature width & 4 / 8 / 256\\
Candidate object slots & 1,024\\
Optimizer / updates & AdamW / 60,000\\
Patches per microbatch / accumulation & 4 / 2\\
Learning rate / weight decay & $3\!\times\!10^{-4}$ / $10^{-4}$\\
Warmup / encoder freeze (updates) & 1,000 / 1,000\\
Encoder learning-rate multiplier & $1/3$\\
Minimum learning-rate fraction & 0.1\\
Gradient norm limit / precision & 1 / BF16\\
Nominal core / context margin & $96\!\times\!384\!\times\!384$ / 8\\
Quality / mask threshold & 0.5 / 0.5\\
Paired-view / replay probability & 0.2 / 0.3\\
Replay capacity / refresh (updates) & 256 / 250\\
Training seed & 31415\\
\bottomrule
\end{tabularx}
\end{table}

\subsection{Supervision}
\label{supp:supervision}
Mask losses use sampled physical locations. With boundary-mask supervision, each eligible instance contributes up to 64 boundary and 64 non-boundary points. Background contributes up to 32 boundary and 1,024 non-boundary points. The non-boundary ignored-region budget is 128 per stratum. These samples are combined with 1,024 uniform global draws, then weighted by the voxel mass of their strata. Ignored and padded locations have zero mask-supervision weight. Separate detail-head targets use 4,096 foreground-classification samples, 2,048 boundary-classification samples and 4,096 affinity pairs; classification samples include positive and negative examples.

\paragraph{Mask matching.}
For a target $Y$ and predicted occupancy $M$, let $w_v$ be the sampling weight. Weighted Dice loss is
\begin{equation}
D(M,Y)=1-\frac{2\sum_v w_vM_vY_v+\epsilon}
{\sum_vw_v(M_v+Y_v)+\epsilon}.
\end{equation}
Balanced BCE averages the foreground and background mean log losses over the classes present, with $\epsilon=10^{-6}$. The logarithms use the smoothed probabilities $(M+\epsilon)/(1+2\epsilon)$ and $(1-M+\epsilon)/(1+2\epsilon)$. Hungarian matching minimizes Dice plus balanced BCE; neither query quality nor slot position contributes to this assignment. Matched-instance losses are averaged equally.

\paragraph{Identity, coverage, and overlap.}
At a target foreground point assigned to query $q$, the identity loss uses the conditional density
\begin{equation}
-\log\frac{\rho_q(\mathbf x)+\epsilon}
{\sum_{r=1}^{Q}\rho_r(\mathbf x)+Q\epsilon}.
\end{equation}
Foreground sampling weights are normalized within each matched instance before averaging instances. Coverage compares $1-\exp(-\sum_q\rho_q)$ with the annotated foreground union using Dice plus balanced BCE. For overlap, define $J_q=\max(M_q-0.5,0)/0.5$. The loss averages $\sum_{q<r}J_qJ_r$ over known locations. It penalizes overlapping mask interiors rather than Gaussian tails.

\paragraph{Quality and auxiliary losses.}
The quality target is the detached IoU of a raw mask thresholded at 0.5 with its matched annotation, using the sampled known support. Unmatched assessed queries have target zero and weight 0.2; matched queries have weight one. Predictions supported only on ignored samples are not assessed. Quality ranking favors a matched query over an overlapping unmatched query in proportion to their quality difference; its precise definition is given in Sec.~\ref{supp:direct}.

Intermediate memberships receive identity and foreground-support losses on the final Gaussian basis. Geometry, activity, and amplitude are detached for these auxiliary terms, so they directly supervise the memberships. A foreign-instance BCE separately balances own foreground, other eligible foreground, and known background. Boundary-mask BCE applies the matched-mask loss to sampled transitions. The detail branch receives foreground, boundary, and local affinity supervision. Regularization penalizes mean foreground density and activity weighted by foreground membership. Table~\ref{supp:losses} lists the coefficients.

\paragraph{Auxiliary objective.}
For the main nuclear model, the auxiliary terms combine as
\begin{equation}
\begin{aligned}
\mathcal L_{\mathrm{aux}}
&=0.25(\mathcal L_{\mathrm{mid,id}}
       +\mathcal L_{\mathrm{mid,fg}})\\
&\quad+0.25(\mathcal L_{\mathrm{foreign}}
       +\mathcal L_{\mathrm{boundary}})\\
&\quad+0.5\mathcal L_{\mathrm{detail,fg}}
       +0.25\mathcal L_{\mathrm{detail,bnd}}\\
&\quad+0.1\mathcal L_{\mathrm{detail,aff}}
       +\mathcal L_{\mathrm{rank}}\\
&\quad+\lambda_{\mathrm{cons}}(t)\mathcal L_{\mathrm{cons}}
       +10^{-3}\mathcal L_{\mathrm{reg}}.
\end{aligned}
\label{supp:eq:auxiliary}
\end{equation}
Here, $\mathcal L_{\mathrm{mid,id}}$ and $\mathcal L_{\mathrm{mid,fg}}$ are the intermediate-membership identity and foreground-support losses, averaged over stages on the detached final Gaussian basis. $\mathcal L_{\mathrm{foreign}}$ and $\mathcal L_{\mathrm{boundary}}$ denote foreign-instance and boundary-mask BCE. The three detail terms supervise foreground, boundaries, and local affinity in the encoder's convolutional detail branch. $\mathcal L_{\mathrm{rank}}$ is the quality-ranking loss defined in Sec.~\ref{supp:direct}. $\mathcal L_{\mathrm{cons}}$ is the overlapping-view consistency loss described below, with coefficient $\lambda_{\mathrm{cons}}(t)$ at optimizer update $t$. $\mathcal L_{\mathrm{reg}}$ sums the foreground-density and activity penalties described above.

\begin{table}[t]
\centering\small
\caption{\textbf{Nuclear training objectives.} Entries are coefficients except for the score-target row; -- denotes an absent term. Ours is the mask-only model. Direct+Q changes score supervision after the shared 12k direct-mask checkpoint. Formulations are specified below and in Sec.~\ref{supp:controls}.}
\label{supp:losses}
\setlength{\tabcolsep}{3pt}
\begin{tabularx}{\columnwidth}{@{}Yccc@{}}
\toprule
Term & Ours & Direct & Direct+Q\\
\midrule
Matched Dice / balanced BCE & 1 / 1 & 1 / 1 & 1 / 1\\
Score BCE & 1 & 1 & 1\\
Matched score target & IoU & 1 & IoU\\
Quality ranking & 1 & -- & 1\\
Instance identity & 1 & 1 & 1\\
Foreground coverage & 1 & 1 & 1\\
Foreign-instance BCE & 0.25 & 0.25 & 0.25\\
Boundary-mask BCE & 0.25 & 0.25 & 0.25\\
Detail foreground & 0.5 & 0.5 & 0.5\\
Detail boundary & 0.25 & 0.25 & 0.25\\
Detail affinity & 0.1 & 0.1 & 0.1\\
Mask-interior overlap & 0.05 & 0.05 & 0.05\\
Overlapping-view consistency & 0.05 & 0.05 & 0.05\\
Intermediate membership identity & 0.25 & -- & --\\
Intermediate membership support & 0.25 & -- & --\\
Gaussian density / activity & 0.001 & -- & --\\
Auxiliary direct-mask objective & -- & 1 & 1\\
\bottomrule
\end{tabularx}
\end{table}

\paragraph{Overlapping-view consistency.}
Each view is matched independently to annotations. Queries from the two views are then paired by source annotation identity, not by query index. At shared physical locations in the overlapping observed cores, we penalize weighted squared differences between their occupancies. For each paired instance, weights balance the present own-interior, own-boundary, other-foreground and known-background strata; instance losses are averaged equally. Both views retain their ordinary supervised losses. The consistency coefficient is zero through update 1,000, increases linearly to 0.05 at update 2,000, and remains fixed thereafter.

\paragraph{Optimization and augmentation.}
Table~\ref{supp:settings} gives the main settings. The backbone is initialized with nnFoundation weights~\cite{harsy2026nnfoundation}; other parameters are learned from scratch. Source intensities are clipped to $[0,1]$ after normalization by their 1st and 99th percentiles. Augmentations include axis flips, right-angle rotations in $xy$, exposure, contrast and gamma changes, and additive noise. Exposure has log-standard deviation 0.12, contrast and gamma 0.08, and noise standard deviation 0.01. Paired-view and adaptive-replay sampling begin after 1,000 updates. Each optimizer update uses eight main patches, with additional paired views when consistency sampling is enabled. The 60k comparisons use their stated training endpoints; shorter controls retain the same learning-rate horizon.

\paragraph{Adaptive replay.}
Each main training patch contributes its source and patch origin to a buffer with at most 256 entries and 16 per source. Hardness is the larger of the mean matched soft-Dice error and the highest score of an unmatched assessed query whose thresholded mask reaches known supervised support. Repeated patches update their score by $h\leftarrow0.9h+0.1h_{\mathrm{new}}$ and become the most recent entry. Excess entries are removed oldest-first within a source; the global cap evicts from a most-represented source.

The in-house sampling group has weight three, each other group weight one; sources are drawn uniformly within the chosen group. Source and replay decisions are shared within a microbatch. Data workers receive a buffer snapshot every 250 updates. From update 1,000, buffered patches are used with probability 0.3, sampled with replacement and weights $1+\min(h,3)$; otherwise, new patches are drawn. Replayed patches receive fresh augmentations. Additional paired views do not update the buffer.

\subsection{Whole-Region Prediction}
Nuclear inference cores shrink to acquisition support where necessary. Per-axis stride is $\max(1,\lfloor3n_{\mathrm{core}}/4\rfloor)$, with the last start shifted in-bounds. Context and alignment padding are outside scored core support. Fields use physical coordinates; labels are assembled on the original grid. Quality selects queries without rescaling fields, and the largest retained field determines each foreground label.

Cross-patch assembly operates on object observations rather than averaging label indices. In overlapping patches, reciprocal mask matches require shared-region IoU of at least 0.5 and an intersection of at least eight voxels. Associations are processed in descending overlap strength. Two observations from the same patch cannot be joined, and an indirect connection is rejected if co-visible observations contradict it.

Within each object, observations are ordered by decreasing clearance from artificial patch faces, then decreasing quality score and increasing patch/query indices. Clearance uses voxel-step units; a patch without an artificial face uses its largest side length. The highest-ranked observation supplies the object; others can extend it outside the preceding observations' fields of view. Objects inherit their best member's ordering, which resolves competing voxels. Background in an unrelated patch therefore does not erase a supported object. Assembly uses predictions and image support, not annotations.

\section{Evaluation and Morphology Groups}
\label{supp:evaluation}

\paragraph{Dataset partitions.}
The public nuclear test evaluation uses seven original C.~elegans test regions and the released NucMM validation regions: four mouse regions and 27 zebrafish regions~\cite{long2009digital,lin2021nucmm}. The latter are reserved for testing here, not checkpoint selection. The NucMM partitions are spatially disjoint within-volume regions. All three in-house test scans are held out from training and validation.

\paragraph{Ethics approval.}
The procedures underlying the in-house imaging data were
approved by the responsible authority.

\paragraph{Annotations and scored instances.}
Annotation totals describe the datasets before eligibility filtering. The ten nuclear validation regions contain 2,641 annotations, of which 2,420 satisfy the instance-scoring criteria. These regions belong to six acquisitions. Eligible nuclei have visible volume at least $0.72\,\mu\mathrm m^3$ and bounding-box extent at least $1.0\,\mu\mathrm m$ in $z$ and $0.3\,\mu\mathrm m$ in $x$ and $y$. Boundary-truncated nuclei satisfying these criteria are included. Voxels of excluded annotations and unknown labels are ignored, not scored as background. A prediction with no remaining scored voxel is ignored.

\paragraph{Matching and aggregation.}
One-to-one matching uses IoU $\geq0.5$. Let $S$ be the sum of matched IoUs. We compute
\begin{equation}
\mathrm{F1}=\frac{2\mathrm{TP}}{2\mathrm{TP}+\mathrm{FP}+\mathrm{FN}},\quad
\mathrm{PQ}=\frac{S}{\mathrm{TP}+\tfrac12(\mathrm{FP}+\mathrm{FN})}.
\end{equation}
PQ combines instance recovery with matched-mask overlap~\cite{kirillov2019panoptic}. For nuclear testing, counts and matched-IoU sums are pooled within each cohort before computing F1 and PQ. Overall is the unweighted mean of the four cohort scores. The shorter training controls use full native validation, not periodic patch-validation estimates.

Foreground Dice measures $2|P\cap G|/(|P|+|G|)$ on known image support, with $P$ and $G$ the predicted and annotated foreground unions. Foreground Dice includes all known annotated foreground; instance metrics apply the eligibility criteria above.

\paragraph{Split and merge involvement.}
An overlap edge between a prediction $p$ and annotation $g$ is present when $|p\cap g|/\min(|p|,|g|)\geq0.5$. An annotation is split-involved if it has at least two prediction neighbors. It is merge-involved if one of its prediction neighbors connects to at least two annotations. Rates count involved annotations, divided by the eligible annotation count. Normalization by the smaller mask includes small contained fragments. Split and merge involvement can overlap and are separate from one-to-one IoU matching.

\subsection{Nuclear Baseline Settings}
All nuclear methods are scored on the same native regions after inverse mapping from their working grids. Training and inference settings are method-specific; epochs, sampled patches and optimizer updates are not interchangeable budgets.

\paragraph{Cellpose variants.}
Cellpose-SAM and CellposeDINO use public weights and fine-tuned models~\cite{pachitariu2025cellpose,cellposeModels2026}. Both are trained for 100 sampling epochs, with checkpoints at epochs 25, 50 and 100. Validation PQ at IoU 0.5 selects epoch 25 for both; the later checkpoints score lower. Each sampling epoch comprises 342 source draws with one plane from each orthogonal view. Their working grids retain native $z$ spacing and use the smaller native in-plane spacing for both in-plane axes. The respective 2D inference patch sizes are 256 and 384 pixels, with prediction batch size two.

\paragraph{u-Segment3D.}
We use the indirect aggregation of orthogonal 2D instance masks described by Zhou et al.~\cite{zhou2025universal}, with the cyto3 model~\cite{stringer2025cellpose3} (software v3.0.8) as the 2D predictor. Public and fine-tuned weights share preprocessing and aggregation. Images are linearly interpolated to an isotropic grid at the smallest native voxel spacing; labels return to the native grid by nearest-neighbor interpolation. The upstream image-based diameter search spans 10--120 pixels in steps of 2.5 per orthogonal view. Fine-tuning runs to epoch 100; validation PQ selects epoch 50 from checkpoints at 25, 50 and 100.

For NucMM mouse, a post-audit inference revision replaces this search with a diameter of 11.458735 pixels in all views, the mean over 291 pre-existing training planes. The revision was checked on the four training regions and applied once to both public and fine-tuned weights, without retraining or changing the other cohorts. The nuclear validation set contains no Mouse region, so this scale calibration uses training data only.

\paragraph{Other nuclear baselines.}
We evaluate public NucVerse3D weights and a model fine-tuned for 100,000 sampled patches (50,000 optimizer updates), with training-derived scale calibration, target radius 10 and $64\times128\times128$ patches~\cite{vergara2026nucverse3d}. Validation PQ selects the final checkpoint from 20k, 60k and 100k sampled patches. EmbedSeg is trained from scratch for 201,600 patches; validation PQ selects the 134,400-patch checkpoint. Inference uses $64\times128\times128$ patches, $32\times64\times64$ strides and seed/foreground thresholds 0.9/0.5~\cite{lalit2021embedseg}. Omnipose 1.1.4 is trained from scratch for 60,000 updates; validation PQ selects update 40,000. It uses target diameter 30, $176\times64\times64$ patches, overlap 32 and 100 flow iterations~\cite{cutler2022omnipose}. These dimensions follow array order $zyx$.

\subsection{Morphology Definitions}
\label{supp:morphology-definitions}
Groups are computed from fully observed ground-truth masks, without model predictions. They are overlapping attributes, not mutually exclusive cell types. Geometric classification requires at least 64 voxels and three voxels of extent per axis in addition to complete observation. With principal-axis variances $\lambda_1\geq\lambda_2\geq\lambda_3$, elongation is $e=\sqrt{\lambda_1/\lambda_2}$ and flatness is $f=\sqrt{\lambda_2/\lambda_3}$. The covariance includes the within-voxel contribution $\operatorname{diag}(\mathbf d^2/12)$, with physical spacing $\mathbf d$. Solidity is $s=V/V_{\mathrm{hull}}$, where the hull encloses the occupied voxel cells.

\begin{table}[t]
\centering\small
\caption{\textbf{Ground-truth morphology groups.} Labels follow the main-paper figure. The five overlapping groups are drawn from 618 fully observed, classifiable nuclei. $N$ is the group size. ``Curved/lobulated'' denotes the connected subset of nonconvex nuclei defined below.}
\label{supp:morphology}
\begin{tabularx}{\columnwidth}{@{}p{0.28\columnwidth}Yr@{}}
\toprule
Group & Criterion & $N$\\\midrule
Elongated & $e\geq2$ & 22\\
Flattened & $f\geq2$ & 52\\
Nonconvex & $1-s\geq0.15$ & 493\\
Curved/lobulated & Nonconvex and connected under both connectivity conventions & 488\\
Tunnel & Positive tunnel count under at least one connectivity convention & 227\\
\bottomrule
\end{tabularx}
\end{table}

For tunnel candidates, we compute connected components $\beta_0$, enclosed cavities $\beta_2$, and Euler characteristic $\chi$, giving $\beta_1=\beta_0+\beta_2-\chi$. We use dual foreground/background connectivities 6/26 and 26/6, with an exterior background shell. A positive $\beta_1$ under either convention identifies a candidate. Group recall retains the image-level one-to-one matches and asks whether each annotated instance is recovered at IoU 0.5; it does not test whether a predicted mask preserves the annotated tunnel.

\section{Control Configurations}
\label{supp:controls}

We specify the interventions and shared training conditions for the controls reported in the main paper.

\begin{figure*}[t]
\centering
\includegraphics[width=\textwidth]{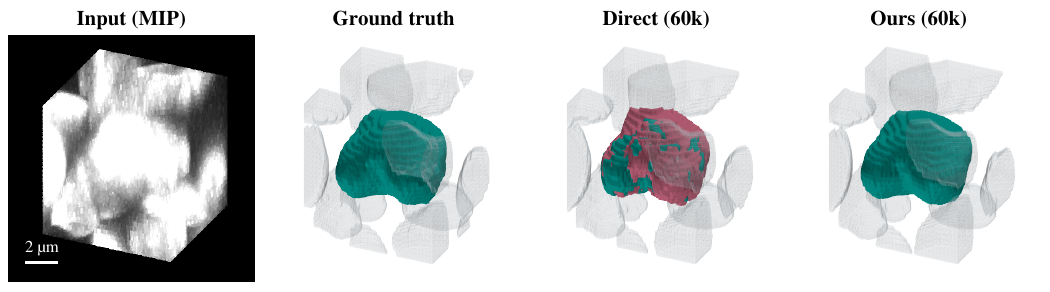}
\caption{\textbf{Foreground recovery and instance identity.} A validation crop predicted by the two 60k decoder systems, shown with a shared camera and physical scale. The direct-mask control fragments the highlighted nucleus; our model recovers it as one instance. Colors distinguish instances connected to this annotation by the overlap criterion in Sec.~\ref{supp:evaluation}; contextual instances are gray. Input intensities are shown as a maximum-intensity projection. Masks are unchanged.}
\label{supp:qualitative}
\end{figure*}

\paragraph{Direct-mask control.}
The Mask2Former-inspired decoder~\cite{cheng2022mask2former} uses the same image encoder, pretrained encoder initialization and 1,024 object queries as our model. Its four stages use 256-dimensional query features and eight attention heads. Each stage applies mask-conditioned cross-attention to an encoder feature level, visiting levels 3, 2, 1, 0 and pooling each to at most 2,048 supported tokens, followed by query self-attention and a feed-forward update. The preceding mask, detached and thresholded at 0.5, gates attention; an empty footprint admits all supported tokens. Query-specific 64-dimensional mask vectors combine with fused multiscale and local detail features through inner products and a query-specific bias. Both systems use the same cross-patch object-association and assembly rules.

Table~\ref{supp:losses} compares their objectives. Both use Dice/BCE matching, but identity is normalized over Gaussian densities in our model and mask probabilities in the direct decoder. Foreground coverage uses $1-\exp(-\sum_q\rho_q)$ and $\max_q M_q$, respectively. Our intermediate losses supervise memberships on the final, detached Gaussian basis. The direct decoder supervises four auxiliary predictions: the initial queries and stages 1--3. Each is independently matched and receives the full per-stage objective, including identity, coverage, overlap, foreign-instance and boundary losses and the applicable score losses. Their mean has weight one; detail-head and view-consistency losses are added once. The comparison therefore evaluates decoder design together with its supervision. Figure~\ref{supp:qualitative} illustrates the resulting distinction between foreground recovery and instance identity.

\subsection{Object-Slot Feedback}
\label{supp:feedback}
The feedback control removes the object-slot context returned to Gaussian components at every decoder stage. Component-to-slot pooling, soft memberships, local feature sampling and geometry updates remain active, as do background context and the feedback projection bias. The intervention isolates the returned object context rather than removing grouping.

The reported comparison evaluates both variants at 30k updates from the same initial model state, with the intervention active throughout training. Losses, data, seed, effective batch size and learning-rate schedule are shared. Adaptive replay is retained, so later sampled patches can differ as the models develop. Both endpoints use full native validation with equal source-scan weighting.

\subsection{Direct-Mask Quality Supervision}
\label{supp:direct}
Two direct-mask branches are evaluated at the reported 30k endpoint. One retains the original objective; the other replaces binary objectness with an IoU target and adds quality ranking for the remaining updates. Effective batch size, learning-rate schedule, data and all other losses are shared, with adaptive replay enabled. The independently trained Gaussian model provides a system reference at the same endpoint.

\paragraph{Quality targets.}
At each supervised decoder stage, let $p_q=\sigma(z_q)$ be query quality, $H_q$ its raw mask thresholded at 0.5, and $Y_j$ a target. Their detached sampled IoU is
\begin{equation}
u_{qj}=\frac{\sum_v w_vH_q(v)Y_j(v)}
{\sum_vw_v[H_q(v)+Y_j(v)-H_q(v)Y_j(v)]}.
\end{equation}
An empty mask has quality zero. For a matched query, the original target is one; the modified target is $u_{qj}$. Unmatched assessed queries retain target zero. BCE is normalized by the sum of query weights, which are one for matches and 0.2 for unmatched queries.

\paragraph{Quality ranking.}
Let $m(j)$ be the matched query for target $j$. An unmatched assessed query $q$ forms a ranking pair if its thresholded mask overlaps that of $m(j)$ on weighted known support and $\Delta_{jq}=u_{m(j),j}-u_{qj}>10^{-6}$. For these pairs $E$,
\begin{equation}
\mathcal L_{\mathrm{rank}}=\frac{1}{4\max(|E|,1)}
\sum_{(j,q)\in E}[\max(0,\Delta_{jq}-p_{m(j)}+p_q)]^2.
\end{equation}
Its weight changes from zero to one. Pair selection and quality targets are detached; gradients pass through the score predictions. Matching remains Dice plus BCE without objectness. Each auxiliary stage has its own matching and the same scoring intervention. Auxiliary stage losses are averaged with unchanged weight one.

\subsection{Geometry, Encoder, and Final Ownership}
The fixed-center variant sets center offsets to zero at the selected anchors while retaining adaptive anchor selection. Children of a shared coarse anchor remain co-located. The comparison therefore includes the change in spatial coverage enabled by moving these children apart. The alternative encoder is smaller and trained from scratch, changing both capacity and pretraining relative to the main model.

The final-ownership comparison uses two reconstruction-enabled continuations from the same 40k checkpoint to 60k updates. In the hard branch, let $q_i^*=\arg\max_{q=1,\ldots,Q}A_{iq}$. Rendering replaces foreground memberships by
\begin{equation}
\widetilde A_{iq}=(1-A_{i,\mathrm{bg}})\,\mathbf 1[q=q_i^*].
\end{equation}
This assigns each component's foreground contribution to one slot while preserving its foreground and background mass. Argmax is not differentiated; gradients pass through the total foreground mass assigned to the selected slot. Ties use the lowest slot index. The soft branch retains $A_{iq}$; intermediate memberships and their auxiliary losses remain soft in both branches.

\section{Stored Object Representations}
\label{supp:tokens}

\begin{figure*}[t]
\centering
\includegraphics[width=0.9\textwidth]{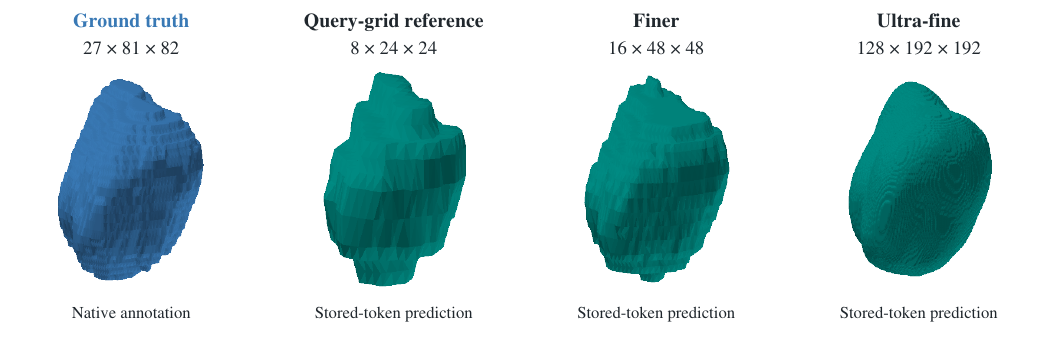}
\caption{\textbf{One stored prediction, finer sampling.} A validation nucleus rendered from the same saved tokens on three query grids. Blue shows the matched native annotation; teal shows the predicted instance. ``Query-grid reference'' is a prediction, not ground truth. Grid dimensions follow $zyx$. Camera, physical field of view ($8.99\times7.33\times7.42\,\mu\mathrm{m}$) and selection thresholds remain fixed, with all retained slots competing. Finer sampling evaluates the stored fields directly, without label interpolation, mesh smoothing or image re-encoding.}
\label{supp:token-grids}
\end{figure*}

\begin{figure*}[t]
\centering
\includegraphics[width=0.9\textwidth]{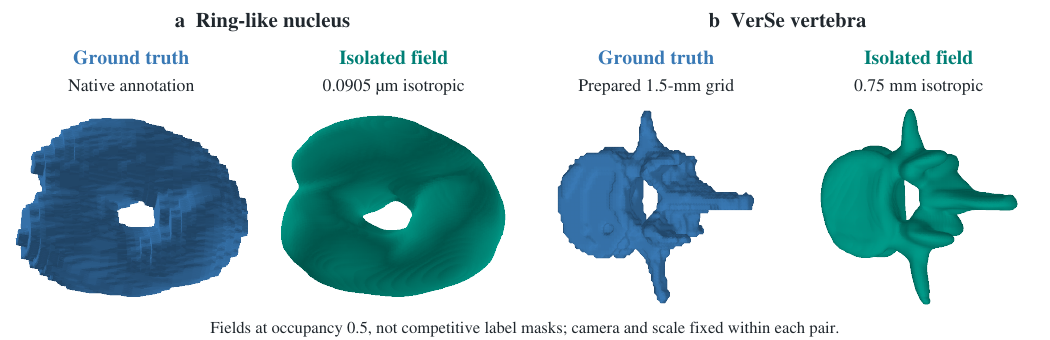}
\caption{\textbf{Instance fields for different object shapes.} Validation examples from the nuclear and separately trained VerSe models. Blue shows ground-truth annotations; teal shows individual predicted instance fields thresholded at 0.5, before competition with other instances. Fields are sampled from stored parameters without image re-encoding or mesh smoothing. Camera and scale are fixed within each pair; physical scales differ between examples.}
\label{supp:ring-verse-fields}
\end{figure*}

\subsection{Export and Rendering}
\label{supp:export}
Each patch stores Gaussian centers, lower-triangular shape matrices, activities, mask amplitudes, retained membership columns and query scores. Shared Gaussian parameters are stored once. Coordinates, image support, original slot identities, thresholds and rendering conventions accompany the parameters. Memberships are exported without renormalization. No input image, encoder feature map or decoder feature is required for rendering.

To render a new grid over the same voxel-cell bounds, its shape, spacing and first-voxel center are changed together. If the lower cell boundary is $\mathbf b$, extent is $\mathbf e$, and new shape is $\mathbf n$, then $\mathbf d'=\mathbf e/\mathbf n$ and $\mathbf o'=\mathbf b+\mathbf d'/2$. This evaluates the same continuous fields at new coordinates. An isolated field can be evaluated from its membership column; reproducing competitive labels requires all retained fields and the original selection rule. Whole-region replay additionally requires the cross-patch associations and assembly order.

\paragraph{Rendering check.}
Six saved mask-only nuclear patch predictions are evaluated without the encoder. All six reproduce their original native-grid labels exactly. Figure~\ref{supp:token-grids} shows the same predicted instance on reference, finer and ultra-fine query grids alongside its native annotation. Only query sampling changes; no label-mask interpolation is used. Figure~\ref{supp:ring-verse-fields} illustrates individual fields for a ring-like nucleus and a vertebra.

\subsection{Concentration of Object Membership}
\label{supp:concentration}
For component $i$ and retained, nonempty local slots $\mathcal Q$, define $b_{iq}=a_i\alpha_iA_{iq}$ and $b_i=\sum_{q\in\mathcal Q}b_{iq}$. The pooled dominant-slot share is
\begin{equation}
R_{\mathrm{dom}}=
\frac{\sum_{\text{patches}}\sum_i\max_{q\in\mathcal Q}b_{iq}}
{\sum_{\text{patches}}\sum_i b_i}.
\end{equation}
For the main mask-only model, $R_{\mathrm{dom}}=99.66\%$ over 50 stored validation patches, comprising 628,256 component observations. Secondary slots receive the remaining 0.34\% of this weighted mass.

This coefficient-based statistic measures assignment concentration, weighted by activity and mask amplitude. It does not integrate Gaussian support over space or measure rendered-mask overlap. Overlapping patches contribute separate component observations.

\section{Optional Intensity Reconstruction}
\label{supp:reconstruction}

The extension adds intensity parameters to the shared Gaussian geometry. In local coordinates $\mathbf u_i$, modulation is
\begin{equation}
\label{supp:eq:modulation}
\begin{split}
T_i(\mathbf x)=1+\sum_{\ell=1}^{K}\big[&c_{i\ell}\cos(\mathbf f_{i\ell}^{\top}\mathbf u_i(\mathbf x))\\
&+d_{i\ell}\sin(\mathbf f_{i\ell}^{\top}\mathbf u_i(\mathbf x))\big].
\end{split}
\end{equation}
The reported model uses $K=8$, sigmoid-bounded intensity amplitudes in $(0,4)$, and $\tanh$-bounded frequency coordinates in $(-6,6)$. Coefficients are parameterized as $0.9\tanh(v)/(1+\sum|\tanh(v)|)$, summing over all $2K$ sine and cosine coefficients of each component, so their total absolute magnitude is below 0.9. Modulations multiply the Gaussian envelopes and intensity amplitudes. A sigmoid predicts the background level; all components contribute without object-membership weighting.

Training adds a sampling-weighted Huber loss with transition parameter 0.1 and coefficient $\lambda_{\mathrm{img}}=0.1$. Image supervision uses known support, including known ignored annotations; mask supervision is unchanged. The main mask-only model uses neither this loss nor the intensity parameters.

\begin{figure*}[t]
\centering
\includegraphics[width=0.8\textwidth]{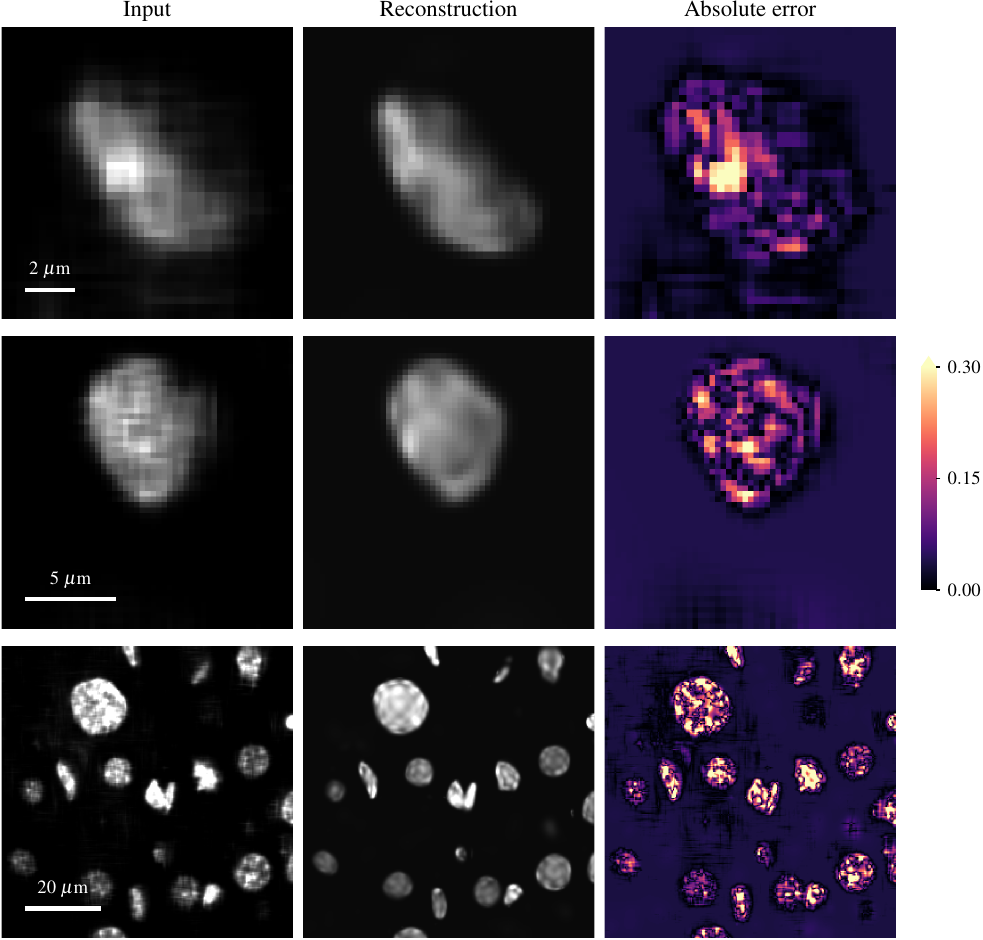}
\caption{\textbf{Intensity rendering from the shared Gaussian representation.} Illustrative validation crops: two individual nuclei and a larger field, shown as input, reconstruction and absolute error. Input and reconstruction share the display range $[0,1]$; error colors saturate at 0.3. Reconstructions are unmodified model outputs. Scale bars indicate physical length.}
\label{supp:recon-figure}
\end{figure*}

\paragraph{Rendering from tokens.}
In two complete prediction cores, rendering the stored parameters reproduces the model's original intensity predictions and instance labels exactly, without another encoder call. This checks export and rendering consistency. Figure~\ref{supp:recon-figure} shows the predicted intensities alongside the input and absolute error for individual nuclei and a larger field.

\section{Protocols for Further Domains}
\label{supp:domains}

The additional domains use separately trained models. These experiments assess applicability across volumetric tasks, not transfer without retraining.

\subsection{Vertebral CT}
The combined VerSe 2019/2020 data~\cite{sekuboyina2021verse} provide 141 training scans from 128 patients, 120 validation scans from 117 patients, and 113 test scans from 110 patients. CT intensities are clipped to $[-1000,1500]$ HU. Our model uses a 1.5\,mm RAS working grid with full in-plane extent and tiling along the superior--inferior axis. Class-agnostic instance F1 and PQ at IoU 0.5 and foreground Dice are evaluated on native grids, including boundary-truncated vertebrae. Scores give each patient equal weight.

The model uses the pretrained nnFoundation encoder, four decoder stages, 64 slots and a detail budget of 4,096 elements. Training runs for 10,000 updates with one patch per microbatch and eight accumulation steps. Learning rate, encoder multiplier, warmup, weight decay and seed follow Table~\ref{supp:settings}. The reported checkpoint is update 9,000, selected by micro-PQ on the fixed validation-patch panel. The external comparator is pretrained TotalSegmentator CT v1.5.7~\cite{wasserthal2023totalsegmentator}, Task252, fold 0, using 1.5\,mm preprocessing without test-time augmentation or local fine-tuning. Its vertebral labels are treated as instances; scoring does not assess anatomical numbering.

\subsection{Mitochondrial Electron Microscopy}
MitoEM uses version-two Human and Rat annotations~\cite{wei2020mitoem}. For each volume, slices 0--399 form the training set and 400--499 the validation set, with $zyx$ spacing $(0.030,0.008,0.008)\,\mu\mathrm m$. Evaluation covers each full $100\times4096\times4096$ validation volume and averages the two scores equally. Both methods are evaluated at IoU 0.5. These are validation regions of the two training acquisitions, not hidden-test challenge scores.

The Gaussian model retains the nuclear decoder dimensions, patch geometry, batch size, learning rates and seed (Table~\ref{supp:settings}). Training runs for 60,000 updates. Micro-PQ on eight fixed validation patches selects update 48,000.

MitoNet-v1~\cite{conrad2023mitonet} is fine-tuned from released weights on Human and Rat training slices for 50,000 updates. It uses batch size 16, $256\times256$ augmented patches, AdamW with a OneCycle maximum learning rate of 0.003, weight decay 0.1 and seed 42. The selected update-40,000 checkpoint maximizes both pooled F1 and PQ at IoU 0.5 across the saved validation-patch evaluations.

\subsection{Particle Micro-CT}
ParticleSeg3D~\cite{gotkowski2023particleseg} uses 35 training subvolumes from 15 samples and six validation subvolumes from four disjoint samples. Testing covers 13 samples, comprising eight in-domain and five out-of-domain samples. Scores average these samples equally and include boundary-truncated particles on the native label grid.

Our model uses native-resolution input without particle-size normalization, four decoder stages, 1,536 slots and an 8,192-element detail budget. Size-targeted training sampling has probability 0.5, without rescaling inputs. Training comprises 40,000 updates. Micro-PQ on four fixed validation patches selects update 34,000. It uses two patches per microbatch and four accumulation steps, head/encoder learning rates $10^{-4}$/$3\times10^{-5}$, 250 warmup updates and seed 271828. Core dimensions and context margin follow Table~\ref{supp:settings}.

The task-specific baseline is trained from scratch for 1,000 epochs with the published pipeline, targeting a 60-pixel reference diameter and a three-voxel border. Intensity statistics use the 35 training patches; author-provided per-sample diameters supply scale information. Epoch 750 is selected from epochs 250, 500, 750 and 1,000 by full-validation, equal-sample PQ. The comparison retains these method-specific preprocessing choices.

\subsection{MSSEG-2016 MRI}
MSSEG-2016 training uses the 15 official training scans, with brain-masked FLAIR and T1 images registered to MNI space. The soft, mask-only model uses a pretrained nnFoundation encoder and is trained for 30,000 updates with effective batch size eight on four GPUs. The final checkpoint uses confidence threshold 0.5, calibrated on six training cases. Anima 4.2 evaluates predictions with the challenge settings: lesions smaller than $3\,\mathrm{mm}^3$ are ignored and detection requires 10\% overlap.

Our means cover 37 test scans, excluding \texttt{center07-08}, whose supplied reference mask is empty. Predictions are evaluated in MNI space. Published challenge results~\cite{commowick2018objective} use native space and are shown separately for context, not as a controlled same-grid ranking.

\FloatBarrier

\end{document}